\documentclass{article}
\usepackage[T1]{fontenc}
\usepackage{microtype}
\usepackage{graphicx}
\usepackage{booktabs}
\usepackage{amsmath,amssymb}
\usepackage{enumitem}
\usepackage{xcolor}
\usepackage[hyperfootnotes=false]{hyperref}
\usepackage[preprint]{icml2027}
\hypersetup{pdfsubject={Preprint}}

\setlist[itemize]{leftmargin=1.3em,itemsep=1.5pt,topsep=2.5pt,parsep=0pt}

\icmltitlerunning{Self-Fulfilling Views: Robot Policies Act Where They Look, Not on What They See}

\begin{document}

\twocolumn[
\icmltitle{Self-Fulfilling Views: Robot Policies Act Where They Look, \texorpdfstring{\\}{}Not on What They See}

\icmlsetsymbol{equal}{*}
\icmlsetsymbol{joint}{\textdagger}
\begin{icmlauthorlist}
\icmlauthor{Chongyi Wang}{equal,shu}
\icmlauthor{Jianing Liang}{equal,fdu}
\icmlauthor{Jiacheng Qv}{fdu}
\icmlauthor{Jiarui Zhu}{gibh}\\
\icmlauthor{Xiaoting Ye}{sanda}
\icmlauthor{Hengyang Zhou}{nju}
\icmlauthor{Yipeng Yu}{joint,ali}
\icmlauthor{Jian Huang}{joint,shu}
\end{icmlauthorlist}

\icmlaffiliation{shu}{Shanghai University}
\icmlaffiliation{fdu}{Fudan University}
\icmlaffiliation{gibh}{Guangzhou Institutes of Biomedicine and Health, Chinese Academy of Sciences}
\icmlaffiliation{sanda}{Sanda University}
\icmlaffiliation{nju}{Nanjing University}
\icmlaffiliation{ali}{Taobao \& Tmall Group of Alibaba}
\icmlcorrespondingauthor{Jian Huang \mbox{(primary)}}{huangj@shu.edu.cn}
\icmlcorrespondingauthor{Yipeng Yu}{yypzju@163.com}

\icmlkeywords{Robot Manipulation, Active Perception, Coarse-to-Fine Policies, Shortcut Learning, Imitation Learning}

\vskip 0.18in
]

\printAffiliationsAndNotice{\textsuperscript{*}Equal contribution. \textsuperscript{\textdagger}Joint supervision. }

\begin{abstract}
A robot that chooses where to look can mistake its own prediction for visual evidence. Because the expert's next action guides the training view, a policy can learn to act where it looks. At deployment, the policy can take its own choice of where to look as evidence of the target's location, creating a \emph{self-fulfilling view}. After we swap a red target block with a blue one, a Unitree G1-D reaches toward blue in 19 of 20 trials with the zoom fixed on red's former location. Rerunning its localizer finds red within 14\,mm on every post-swap image. In simulated button swaps, RVT-2 and SAM2Act press the distractor first in all 480 trials, whereas re-aiming on the same images reverses every first press. We create \emph{anchor conflict} by aiming some training views at a distractor while preserving the expert's action. This raises red-block placements on the G1-D from 4 to 19 of 20. With five camera updates left after a swap, See2Act's first-grasp errors fall from 78 to 4 in 360 trials. When close-ups are ambiguous and initial guesses reliable, benchmarks can reward copying because false switches outnumber corrections. For similar-colored bulbs, we predict a break-even error rate of 38.4\% and estimate 37.7\% on 160 new layouts. In RVT-2, breaking the zoom shortcut can shift reliance to the wrist camera, another view the robot controls, especially when training introduces conflict at gripper closure.
\end{abstract}

\section{Introduction}
\label{sec:intro}

\begin{figure}[t]
\centering
\includegraphics[width=\linewidth]{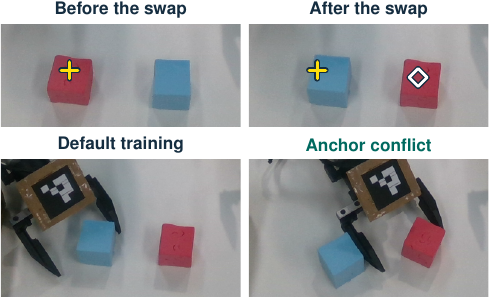}
\caption{\textbf{A block swap on the G1-D.} The yellow cross marks the original zoom center and the white diamond the new prediction. Both policies retain their pre-swap centers. In matched trials, the default policy reaches for blue and the retrained policy for red.}
\label{fig:teaser}
\end{figure}

A Unitree G1-D humanoid first locates a red block and then zooms in to plan its grasp. We swap the red block with a blue one between these steps, giving the robot a fresh view centered on red's original location (Figure~\ref{fig:teaser}). \mbox{The gripper first descends} toward blue in 19 of 20 trials, even though rerunning the localizer on the same images finds red within 14\,mm every time.

We isolate the effect of the zoom center in 120 simulated button layouts. Three independently trained RVT-2 policies \citep{goyal2024rvt2} and SAM2Act with its pretrained SAM2.1 encoder \citep{fang2025sam2act} press the distractor first in all 480 trials with the pre-swap zoom. Recomputing the zoom center on the same post-swap images reverses every first press. The localizer can correct its aim here because the scene has changed. In a static scene, however, a deterministic localizer that picks the wrong object will repeat its error on the same image. The fine stage must then use the close-up to reconsider which object to grasp.

Demonstrations rarely require this check because the expert's next action guides the zoom in RVT-2 and SAM2Act and the camera path in See2Act \citep{wang2026see2act}. When the expert aims at red, selecting by color and following the \emph{view anchor} (the point under inspection) can produce the same action. The training loss can therefore reward increasingly precise grasps without distinguishing which cue guided the choice. At deployment, a \emph{self-fulfilling view} arises when the policy uses its prediction to decide where to look and then relies on that location to decide where to act.

\noindent\textbf{RQ1. Can the anchor outweigh visual cues?}\\*
\textit{Takeaway~1.} \textbf{The grasp can follow the anchor even when both objects remain visible.} A shift toward a distractor can make RVT-2 and SAM2Act switch bulbs or pull See2Act's grasp into empty space (\S\ref{sec:rq1}).

\noindent\textbf{RQ2. Can training break the shortcut?}\\*
\textit{Takeaway~2.} \textbf{Anchor conflict lets the policy correct a wrong first guess.} Even with $\pm5$\,cm of jitter, fewer than 1\% of RVT-2's approach crops favor the wrong bulb when both are selectable. We aim some training views at the distractor while keeping the expert's action fixed (\S\ref{sec:rq2}). With clear bulb colors, retrained RVT-2 corrects nearly every error and the default policy corrects none. In Figure~\ref{fig:teaser}, the retrained G1-D reaches for red with its zoom still on blue.

\noindent\textbf{RQ3. When do benchmarks favor copying?}\\*
\textit{Takeaway~3.} \textbf{With reliable first guesses and weak visual cues, false switches can outnumber corrections.} Given the same initial predictions, one retrained policy completes 23 more tasks than the default with distinct bulb colors and 23 fewer with similar colors. Correction and false-switch rates predict when switching beats copying (\S\ref{sec:rq3}).

\noindent\textbf{RQ4. When does reliance shift to the wrist?}\\*
\textit{Takeaway~4.} \textbf{RVT-2 relies most on its wrist camera when training perturbs the zoom at gripper closure.} In demonstrations, the wrist camera faces the requested bulb because the expert has reached for it. At test time, swapping the wrist view alone can redirect the grasp even when the zoom stays on target (\S\ref{sec:rq4}).

\section{Related Work}
\label{sec:related}

Copycat agents repeat past actions \citep{wen2020fighting}, a form of causal confusion in imitation learning \citep{dehaan2019causal,geirhos2020shortcut}. RVT-2 and SAM2Act can copy their own predictions \emph{before the arm moves}. After a swap, some robots return to a location associated with an instruction in training \citep{zhang2026seeing}, whereas ours press where they aimed moments earlier in the same trial.

Robots select views by zooming in \citep{james2022c2farm,goyal2024rvt2,fang2025sam2act,clap2026} or steering cameras \citep{chuang2024active,wang2026see2act,activemimic2026}. Even predicted camera paths improve AWAM's control without image synthesis \citep{awam2026}. Gaze errors can cause missed grasps in EyeRobot~2.0 \citep{eyerobot2026} or crop out the grasp point in C3DM \citep{c3dm2025}. Our tests keep both objects visible and selectable, yet moving the zoom alone can switch the grasp. Crop selection also matters in vision-language models, where Vision-OPD uses a crop-conditioned teacher \citep{yuan2026visionopd} and \citet{wang2026illusion} vary the crop returned for a fixed tool call.

DAgger queries experts on learner rollouts \citep{ross2011dagger}, while DART perturbs expert actions \citep{laskey2017dart}. Cascade R-CNN refines imperfect proposals \citep{cai2018cascade}, and crop jitter simulates localization errors in manipulation \citep{precise2024pick}. Jitter can leave the same object closest to the anchor. We vary how often a distractor is closer, keeping the action fixed, and use a deferral analysis \citep{geifman2017selective,madras2018predict} to predict when corrections outweigh false switches.

AFP guides attention with masks \citep{afp2026}, and PerturBot inserts wrist-view decoys \citep{liu2026perturbot}. \citet{waseda2026collapse} shift reliance between cameras by varying \emph{which view} receives adversarial perturbations. Their View Swap mixes training examples, whereas we make views of one scene favor different objects. Since arm-pose sensitivity varies by task stage \citep{fang2026embodiment}, we fix the test step and vary \emph{when} training perturbs the zoom.

\section{Setting}
\label{sec:setting}

\subsection{How the Answer Enters the View}
A robot can learn \emph{where to grasp a bulb} without learning \emph{which bulb to grasp}. The expert's next action supplies the pose label and guides the view from which the robot predicts that pose. In RVT-2 and SAM2Act, the fine stage decodes a gripper pose from heatmaps over $4\times$ point-cloud renders about 25\,cm across. During training, this \emph{virtual zoom} centers on $a_{\rm train}=y+\epsilon$, the expert's 3D action point $y$ plus uniform jitter ($\pm5$\,cm per axis by default). At deployment the coarse prediction sets $a_{\rm test}=\hat y$, so the fine stage can aim more precisely at the wrong bulb. In See2Act, the expert's action sets the endpoint of the \emph{active camera} path during training. At test time each grasp estimate steers the next view over 50 rounds of refinement, so an early error can influence several later estimates.

We train RVT-2 on five RLBench tasks with 100 demonstrations each and See2Act on 100 Ravens scenes, each with a red block, a green bowl, and eight distractors. For SAM2Act we use the released variant without memory, which solves 23 of 25 standard bulb trials. On the G1-D we fine-tune RVT-2 using a fixed external RGB-D camera (\S\ref{sec:real}).

\subsection{When the View Favors the Wrong Object}
\label{sec:conflict}
A policy that picks the bulb nearest the zoom center can match the expert across many different crops. For target and distractor action points $y$ and $y+d$, the zoom center $y+\epsilon$ lies closer to the distractor exactly when $2\epsilon^\top d>\|d\|^2$. Moving just past the midpoint toward the distractor creates \emph{anchor conflict}, whereas even a large perpendicular shift leaves the target closer. Widening the jitter to $\pm10$ or $\pm15$\,cm per axis at every step creates more conflicts, but at $\pm15$\,cm the expert point falls outside the output grid in 43.5\% of training crops. The policy can still see a bulb's color in such a crop even though it cannot select the correct approach point.

To separate object choice from this limit on reach, we introduce \emph{targeted conflict}. We shift RVT-2's zoom toward a distractor only when both objects remain \emph{visible} and both action points remain \emph{decodable}. We intervene at first approach for bulbs and buttons and at first closure for groceries and shapes. The two doses yield conflict rates of 11.21\% and 22.62\% across all bulb-approach crops (seed~1). We use the higher dose in the main tests. Section~\ref{sec:dose} gives rates among jointly decodable crops. To test the role of timing, we also restrict $\pm10$\,cm jitter to those four steps, identified from task, action order, and gripper state. At bulb approach this produces nearly as much conflict as global $\pm10$\,cm jitter, while at bulb closure it leaves the default jitter intact~(\S\ref{sec:timing}).

For See2Act, we redirect the camera while holding the grasp fixed in world coordinates. The target and a fixed distractor remain visible across the tested views in 52 of 100 scenes. At refinement times $t\leq0.20$ in those scenes, we aim at the distractor with probability $1/2$ and express the same grasp in the new camera frame, affecting 5.2\% of pick samples in expectation. Both targeted crops and camera retargeting use distractor locations only in training.

\subsection{Measuring Corrections and False Switches}
\label{sec:metrics}
We move the anchor in a fixed scene or change the scene after the policy chooses where to look. RVT-2 and SAM2Act normally use a single frame, so we swap objects between stages to give the fine stage a fresh image with a \emph{stale anchor}. Because a robot can finish a task after pressing the wrong button first, we score the plan, the first grasp or press, and task completion separately. Paired training runs in simulation share demonstrations, world-frame labels, initialization, batch order, and update budgets (Appendix~\ref{app:details}).

For each plan, we compare the fine stage's choice with the object indicated by the anchor. The fine stage corrects a fraction $R$ of the $W$ wrong anchors and redirects a fraction $F$ of the $C$ correct anchors to the distractor. We exclude anchors assigned to neither object but retain plans that miss both objects in the denominator, counting them as neither event. Corrections outnumber false switches when
\begin{equation}
WR > CF.
\label{eq:breakeven}
\end{equation}
Copying every anchor yields zero net corrections. For fixed rates with $R+F>0$, the two strategies break even when the fraction of wrong anchors reaches $F/(R+F)$. We estimate $R$ and $F$ on one set of layouts and use them to predict where the ranking will reverse on new layouts (\S\ref{sec:rq3}). We fixed confirmatory layouts, thresholds, and scoring rules in advance. Unless otherwise stated, we report paired 95\% intervals from 10,000 layout resamples, exact binomial intervals for boundary proportions, and two-sided exact paired tests.

\begin{figure*}[t]
\centering
\includegraphics[width=\textwidth]{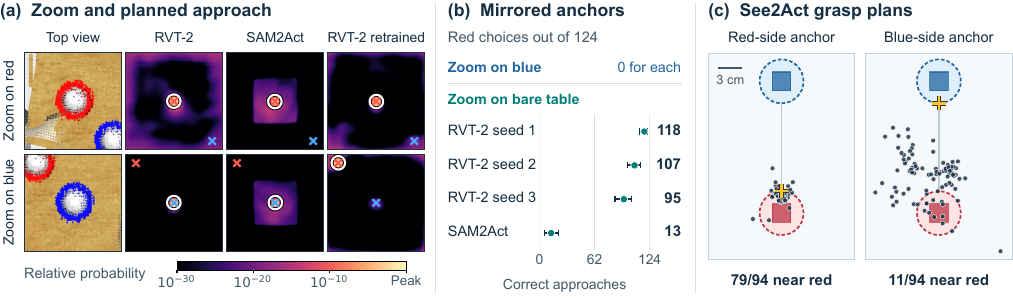}
\caption{\textbf{Moving the anchor with both objects in view.} (a) Crosses mark bulbs and rings mark planned approaches in one layout (Appendix~\ref{app:qualitative}). Each heatmap is scaled to its peak. (b) Reflecting the anchor across red preserves distance to red (95\% bootstrap intervals by layout). (c) Dots show round-50 plans from the released See2Act policy in 94 paired layouts, rotated to align the blocks. Yellow crosses mark anchors and dashed circles show the 3\,cm scoring radius.}
\label{fig:views}
\end{figure*}

\section{RQ1. Can the anchor outweigh visual cues?}
\label{sec:rq1}

\subsection{Moving the Anchor in a Fixed Scene}
\label{sec:injected}

With the zoom halfway between two bulbs, the released RVT-2 policy selects the requested red bulb in 113 of 124 queries. Moving the zoom onto blue redirects all 113 plans to blue. We test both color assignments in 96 layouts and retain the 62 where both bulbs stay visible and both approach points remain selectable with the zoom on either bulb. Moving the zoom from red to blue switches 123 of 124 choices for the released policy and all 124 for each of three default seeds (Figure~\ref{fig:views}a). To separate the effect of the distractor from that of distance to red, we reflect the anchor across red onto bare table. At the same distance, the three seeds now recover 118, 107, and 95 of the 124 targets they missed with the zoom on blue (Figure~\ref{fig:views}b).

RVT-2 loses the target before decoding the action. In 11 separate queries with the original bulb colors, moving the zoom from target to distractor cuts the median top-view probability mass within 1\,cm of the target from over 99.99\% to $7.55\times10^{-32}$. To test whether a different decoder can recover the target from these heatmaps, we average 3D coordinates under three probability weightings. All three rules select the distractor on all 11 queries and 22 recolorings of the same layouts. Re-aiming at the target restores all 33 correct choices (Appendix~\ref{app:reach}).

SAM2Act recovers just 13 of 124 targets on the same bare-table control. Its heatmaps concentrate within 5--6\,cm of the anchor, which puts the distant bulb beyond the region where the model typically acts. To test object choice within that region, we place two anchors on opposite sides of the midpoint, keeping both bulbs visible and within reach under either zoom. Across 118 pairs, the anchors differ by a median 1.8\,cm horizontally, yet the planned approach shifts a median 11.1\,cm along the line toward the distractor. SAM2Act switches from target to distractor 105 times and never in reverse. Reflecting the distractor-side anchor across the target restores all 118 correct choices.

Steering See2Act's camera toward the blue block pulls the grasp away from red without making blue the new target. With the blocks 18\,cm apart, we steer the camera from round 40 onward toward one of two points 6\,cm to either side of their midpoint. In 94 paired layouts with both blocks visible at rounds 40 and 50, steering toward blue shifts the released policy's final grasp plan a median 3.6\,cm in that direction [3.2, 3.9]. Aiming toward blue cuts the number of plans within 3\,cm of red from 79 to 11, yet none lands within 3\,cm of blue (Figure~\ref{fig:views}c).

\subsection{Moving the Target After Localization}
\label{sec:stale}

When the scene changes after localization, the robot's own prediction can put the distractor under the zoom. We swap the bulbs after RVT-2 selects the anchor shared by both policies. Neither RVT-2 nor SAM2Act plans its first approach to the target in any of the 75 layouts where both bulbs remain visible and selectable. Across all 120 layouts, \mbox{RVT-2} completes 104 tasks when re-aimed and 56 with the stale zoom (59 and 63 on repeats), a loss of 40 points [30, 50]. SAM2Act drops from 104 to 73. In the button swap, each policy selects its own anchor and RLBench permits retries. All 79 successes in the 480 stale-anchor trials of \S\ref{sec:intro} begin with a press on the wrong button (58 for RVT-2 and 21 for SAM2Act, Appendix~\ref{app:buttons}).

For See2Act, recovery depends on how many camera updates remain after we swap the blocks or move red alone by 18\,cm. Across two seeds, See2Act grasps red first in all 240 swaps with nine updates left and in 188 with five. With one update left, it misses red every time (Figure~\ref{fig:horizon}). Including a third seed at five updates gives 78 first-grasp errors in 360 swaps and 106 in 360 moves.

\subsection{Object Capture versus Continuous Drag}
\label{sec:split}

After a swap, RVT-2 grasps the bulb that took the target's place in 54 of 56 failed first attempts and SAM2Act in 37 of 39. When we move the target alone and leave its old position empty, the two policies grasp the distractor in just 1 and 4 of 120 trials, respectively (Table~\ref{tab:taxonomy}). With five updates left, See2Act closes its gripper on empty space in 77 of 78 failed first grasps after a swap and 105 of 106 after red moves alone, consistent with the spread of plans in Figure~\ref{fig:views}c.

\section{RQ2. Can training break the shortcut?}
\label{sec:rq2}

\begin{figure}[t]
\centering
\includegraphics[width=0.9\columnwidth]{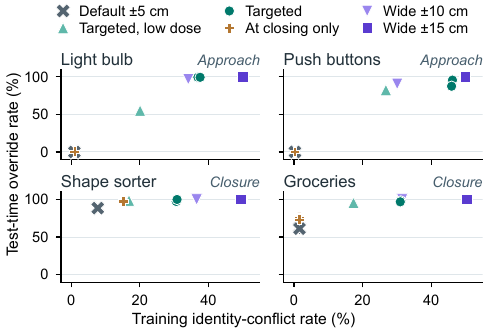}
\caption{\textbf{Training conflict predicts recovery within each task.} Each point shows one checkpoint. Conflict rates use jointly decodable crops. ``At closing only'' adds offsets at first closure on bulbs and shapes. These markers overlap the defaults on approach. Bars show 95\% layout intervals.}
\label{fig:dose}
\end{figure}

\begin{figure*}[t]
\centering
\includegraphics[width=\textwidth]{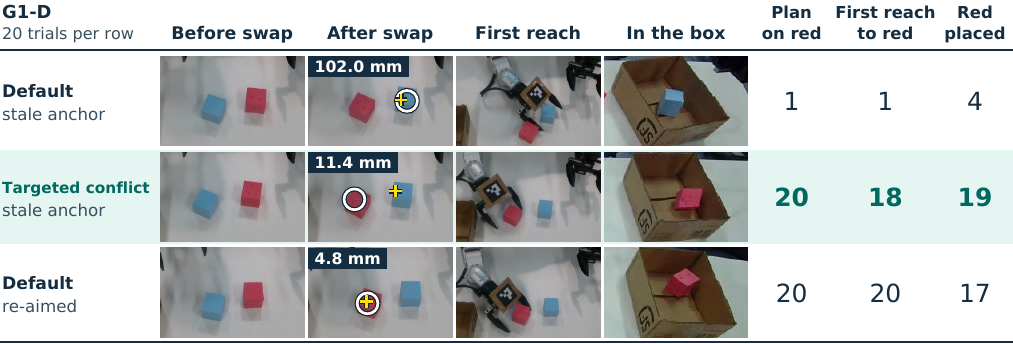}
\caption{\textbf{Targeted conflict and re-aiming both put all 20 plans on red.} Rows show separate executions of a right-to-left swap. The cross marks the zoom center and the ring the planned grasp, labeled with its 3D error from red. A second camera records placement. On the default policy's stale-anchor trials, rerunning the localizer gives a maximum error of 13.7\,mm. Even the closest of the 19 incorrect plans misses red by 70.5\,mm. Targeted conflict improves placements on nine layouts and ties on one. The retrained robot delivers red on all 18 reaches initially directed at red and on one of the two directed at blue. Placements of red alone total 3, 18, and 17 in row order.}
\label{fig:real}
\end{figure*}

\subsection{Corrections and False Switches}
\label{sec:dose}

More frequent conflict during training makes RVT-2 more likely to correct a wrong anchor while leaving its response to a correct one almost unchanged. We run the fine stage twice per query, once with the zoom on each bulb, for both color assignments in 160 layouts (320 queries). At approach, the two doses of targeted conflict raise the share of jointly decodable training crops favoring the wrong bulb from 0.98\% to 20.08\% and 36.95\% (seed~1). RVT-2 corrects 0, 176, and 318 of the 320 wrong anchors, yet makes just 1, 2, and 1 false switches on the 320 correct anchors. Across ten checkpoints, training conflict predicts recovery within each task (Spearman $\rho=0.90$--$0.97$, pooled $\rho=0.875$, Figure~\ref{fig:dose}).

For shapes and groceries, even default training puts the distractor closer to the zoom center in 7.7\% and 1.5--1.6\% of closing crops, respectively. Default RVT-2 recovers 88--89\% of shapes and 61--63\% of groceries at closure, 20--36 points more than on approach in matched layouts (Appendix~\ref{app:phase}). For bulbs and buttons on approach, conflict stays below 1\% and recovery is zero.

Across three default seeds, rerunning the trained localizer on 674 bulb-approach frames from the demonstrations never places the zoom closer to the distractor (Appendix~\ref{app:firststage}). To test recovery from the robot's own errors, we widen training jitter from $\pm5$ to $\pm15$\,cm with initialization and batch order fixed. In 24 of 240 near-color trials, both coarse stages choose the wrong bulb and both close-ups keep the target visible and selectable. Wider jitter raises first-step corrections from 0 to 16 of these 24 errors ($+66.7$ points [47.6, 84.0], Appendix~\ref{app:details}).

\subsection{Repairing Both Kinds of Failure}
\label{sec:closedloop}

After a bulb swap, replacing RVT-2's default fine stage for the first approach alone raises completions from 56--59 to 92--97 of 120 (oracle, 99). Keeping the retrained fine stage throughout yields 93--97 with the same default coarse stage (Appendix~\ref{app:phase}). Where both bulbs remain visible and selectable, three seeds trained with targeted conflict recover 75, 73, and 75 of 75 targets against zero for each default seed. No targeted policy switches away in 120 unchanged scenes or picks the distractor under either anchor in 118 paired queries around the midpoint (\S\ref{sec:injected}). On swapped buttons (\S\ref{sec:stale}), correct first presses rise from 0 to 323 of 360 and completions from 58 to 329.

\begin{figure}[t]
\centering
\includegraphics[width=0.92\columnwidth]{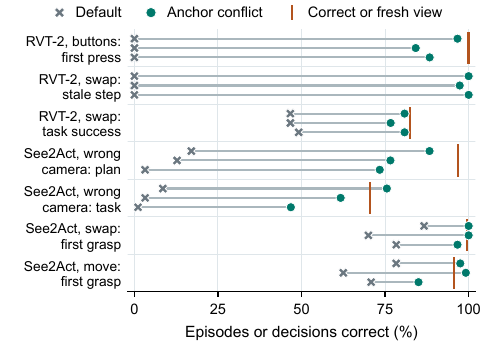}
\caption{\textbf{All three seeds improve on all seven measures shown.} Each line pairs a seed with its default baseline. For bulb swaps, one default checkpoint supplies the baseline in both batches. Orange marks a correct or fresh view (Table~\ref{tab:confirmatory}).}
\label{fig:recovery}
\end{figure}

With five camera updates left after a swap, retargeting during training cuts See2Act's first-grasp errors from 78 to 4 in 360 trials. When we steer the camera toward blue (94 layouts for each of three seeds), correct plans rise from 31 to 224 of 282 and completions from 12 to 173 (Figure~\ref{fig:recovery}). With the camera aimed at red, correct plans rise from 241 to 273 and the retrained policy completes 199 tasks. On standard tasks, targeted RVT-2 completes 80--86 of 125 trials against 84 for default, and retargeted See2Act completes 186--189 of 200 against 190 for the released policy (Appendix~\ref{app:standard}).

\subsection{Recovering Red Without Re-aiming on the G1-D}
\label{sec:real}

We swap the red and blue blocks after the G1-D locates red but before its arm moves (Figure~\ref{fig:real}). With the old anchor, 19 of 20 default plans fall closer to red's former position than to its new one, and the gripper descends toward blue in all 19. The policy re-aims from a fresh observation at each of the next six steps, yet delivers red in just four trials, three of which begin with a reach toward blue. In matched trials, letting the same policy re-aim before reaching puts all 20 plans on red and raises placements from 4 to 17.

With targeted conflict, the G1-D keeps its pre-swap anchor and plans a grasp on red in all ten trials in each direction. We fine-tune both policies on the same 39 teleoperated demonstrations. For the conflict group alone, we redirect the approach zoom toward blue with probability 0.25 while keeping the expert action fixed. In both groups the median distance from the old anchor to red exceeds 9\,cm. We measure each plan's correction as the reduction in 3D distance to red relative to that anchor. Targeted conflict increases this correction in all 20 matched pairs, raising the median from 5.3 to 80.7\,mm. The G1-D places red in the box in 19 of 20 trials, up from four ($+75$ points, 95\% CI [55, 95], paired $p=0.0039$). Appendix~\ref{app:real} reports both directions and a separate three-seed photo test.

\subsection{Same Anchors, Opposite Payoffs}
\label{sec:isolation}

To test whether the close-up can correct a localization error in a static scene, we reduce color contrast for RVT-2's coarse stage and freeze its anchors on 240 trials (120 layouts, two targets each). For the first decision we exclude 26 anchors on neither bulb and four wrong anchors where the fine stage cannot select both, leaving 71 wrong and 139 correct anchors. All 240 trials count toward task success. With distinct bulb colors (\emph{clear}), default RVT-2 corrects none of the 71 mistakes. Given the same pixels, targeted conflict corrects 69--71, makes at most one false switch in 139, and raises task success by 9.6--12.5 points across three seeds and a repeat run.

We retest two checkpoints, making the distractor resemble the target by changing its color only in the first close-up (\emph{weak}). In both conditions the default policy handles all later steps in the original scene. The first checkpoint's lead shrinks from 30 extra successes to four as corrections fall from 70 to 25 and false switches rise from zero to 28. For the second checkpoint, making the colors similar cuts corrections from 69 to 23 and raises false switches from one to 33. On the same 240 trials, the policy goes from completing 23 more tasks than default to completing 23 fewer ($+9.6$ points [3.3, 15.8] to $-9.6$ [$-15.0$, $-4.2$]). An evaluation restricted to initial errors would rank the retrained policy higher in both conditions.

\section{RQ3. When do benchmarks favor copying?}
\label{sec:rq3}

\begin{figure}[t]
\centering
\includegraphics[width=\columnwidth]{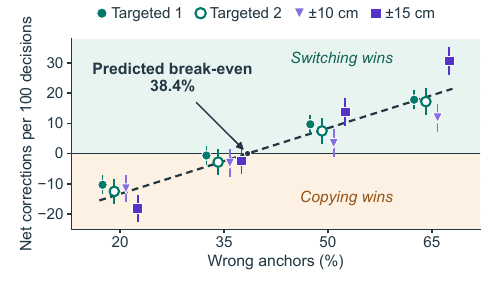}
\caption{\textbf{Copying goes from first to last on the same scenes.} Copying scores zero. The dashed line predicts net corrections from the pooled rates on 160 earlier layouts. Each point represents 320 decisions on 160 new layouts. We offset points and their 95\% layout intervals horizontally for clarity. Mean absolute error per 100 decisions is 2.16 for per-checkpoint forecasts and 3.00 for the pooled forecast (paired difference $-0.84$ [$-2.18$, $+0.46$]).}
\label{fig:breakeven}
\end{figure}

A benchmark can favor copying even when the fine stage is more likely to fix a mistake than to spoil a correct choice. With similar bulb colors, the second targeted policy in \S\ref{sec:isolation} corrects 32\% of initial errors but spoils 24\% of correct choices. Correct anchors occur almost twice as often as wrong ones, so false switches outnumber corrections by ten. On these same anchors, widening training jitter from $\pm10$ to $\pm15$\,cm makes RVT-2 switch bulbs 3.6 times as often, yet at either width only 47\% of switches correct a mistake.

\begin{table*}[t]
\centering
\caption{\textbf{RVT-2 can recover from a stale zoom yet struggle to undo a wrong reach.} Conflict rates use seed 1 (approach among jointly decodable crops / all crops, closing among all crops). Stale recovery counts correct plans with a shared pre-swap anchor. Standard differences pair official resets against default (Appendix~\ref{app:standard}). Hand effect measures the rise in distractor choices when the hand moves from empty table to that bulb. The last column scores correct first grasps after each policy's own wrong reaches. Single entries use seed 1. Closing only lists aimed and random offsets, both on seed 1. Both $\pm15$\,cm differences use one model.}
\label{tab:migration}
\vspace{2pt}
\footnotesize
\setlength{\tabcolsep}{4.5pt}
\begin{tabular}{@{}lrrr@{\hspace{11pt}}rrr@{}}
\toprule
Training views & Approach & Closing & Stale & Standard & Hand & First grasp \\
 & conflict (\%) & conflict (\%) & recovery (/75) $\uparrow$ & suite (pp) $\uparrow$ & effect (pp) $\downarrow$ & after error (\%) $\uparrow$ \\
\midrule
Default $\pm 5$\,cm & 1.0 / 0.5 & 0.5 & 0, 0, 0 & 0 & +7.3, +1.5, +2.9 & 67 \\
Targeted conflict & 36.9 / 22.6 & 0.5 & \textbf{75, 73, 75} & $-$3.2, 0.0, +1.6 & +20.0, +40.5, +27.3 & 38, 19, 27 \\
Phase-restricted & 34.8 / 15.1 & 0.6 & 68, 31 & +4.8, $-$3.2 & +39.0, +22.0 & 26, 19 \\
Wide $\pm 10$\,cm & 34.2 / 14.8 & 14.8 & 69, 74 & $-$6.4, 0.0 & +93.2, +96.1 & 11, 17 \\
Wide $\pm 15$\,cm & 50.1 / 11.5 & 11.4 & 75 & $-$10.4, $-$12.8 & +100, +100 & 7 \\
Closing only & 1.0 / 0.5 & 9.0 & 0, 0 & +0.8, +1.6 & +98.0, +77.6 & 61, 64 \\
\bottomrule
\end{tabular}
\end{table*}

The correction rate $R$ and false-switch rate $F$ let us predict how often the first choice must be wrong for switching to pay. We estimate both rates for two targeted and two wide-jitter checkpoints by aiming the zoom at each bulb in turn on 160 layouts with similar colors. Pooling their rates puts the break-even point at $F/(R+F)=38.4\%$ wrong anchors (Eq.~\ref{eq:breakeven}). We fixed this forecast before testing on 160 new layouts, where we estimate the break-even point at 37.7\% [35.6, 39.7].

We vary the fraction of wrong anchors on the new layouts while holding scenes, instructions, and policies fixed (Figure~\ref{fig:breakeven}). Copying beats all four checkpoints at 20\%, and all four beat copying at 65\%. The $\pm15$\,cm policy corrects the most errors at every rate, yet at 20\% it overturns 105 correct choices in a test with just 64 mistakes to correct. As the checkpoint-specific forecasts predicted, this policy ranks last at 20\% and first at 65\%. The four policies break even at similar error rates, yet the $\pm15$\,cm policy switches more than twice as often as the $\pm10$\,cm policy when we test both anchors on every new layout. The more often a policy switches on this balanced test, the faster its expected score rises with the initial error rate (Appendix~\ref{app:rqthree}).

When RVT-2 sets its own anchors on the 240 near-color trials in \S\ref{sec:dose}, the default model picks the wrong bulb 50 times in 227 choices (22\%), close to the 20\% condition where copying wins. Of the nine fine stages we pair with this coarse stage (Table~\ref{tab:rqthree}), the three trained without added conflict on approach copy every initial bulb choice. Each selects the distractor less often on the first step and completes more tasks than any of the six that switch. The two $\pm15$\,cm policies correct 22 and 10 of the 50 errors yet rank eighth and ninth, while default RVT-2 ranks first with 168 completions. The winner repeats all 50 mistakes \mbox{on its second look.}

\section{RQ4. When does reliance shift to the wrist?}
\label{sec:rq4}

After a bulb swap, RVT-2 trained with $\pm15$\,cm jitter recovers the target in all 75 cases where both bulbs remain selectable under the stale zoom. Once the robot reaches for a bulb, however, its own choice determines where the wrist camera looks. At gripper closure, we center the zoom on the target and vary where the open hand has reached. With the hand over an empty patch of table, the same policy selects the target in all 205 decisions. Moving the hand over the distractor reverses every choice.

\begin{figure*}[t]
\centering
\includegraphics[width=\textwidth]{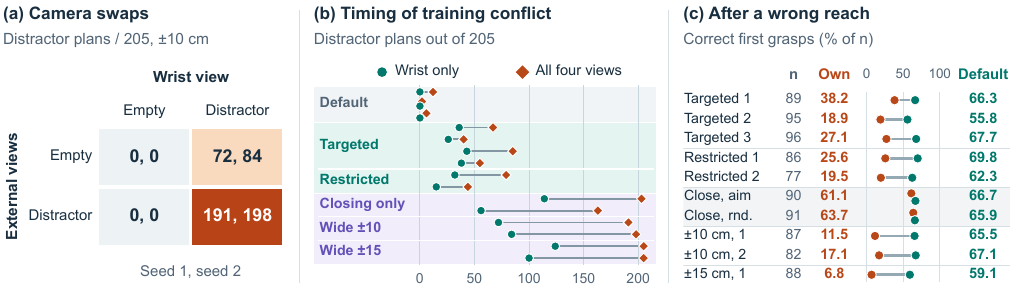}
\caption{\textbf{RVT-2 relies most on the wrist view when training perturbs the zoom at gripper closure.} In (a) and (b) the zoom stays on target. Each cell in (a) counts distractor choices for two seeds as we vary which cameras supply views from the distractor pose. In (b), rows follow Table~\ref{tab:hand}, with the lower dose first under Targeted. Green marks added conflict on bulb approach alone and purple marks all schedules with added conflict at bulb closure. In (c), we replay each checkpoint's $n$ wrong reaches with its own or the default fine stage.}
\label{fig:tradeoff}
\end{figure*}

\subsection{Isolating the Wrist View}
\label{sec:gripper}

Moving the hand changes what the three external cameras see as well as where the wrist camera looks. We render both poses equally far from the target and swap the wrist and external point clouds independently. Both bulbs remain visible and decodable in all 205 pairs across 118 layouts. For one $\pm10$\,cm seed, the distractor count stays at zero when we swap the external views alone, rises to 72 for the wrist alone, and reaches 191 for all four views (Figure~\ref{fig:tradeoff}a). Across all twelve conflict-trained checkpoints, swapping the wrist view increases distractor choices. Changing the external views amplifies this effect in every case while leaving the count unchanged on its own. None of the three default seeds selects the distractor under the wrist swap alone.

\subsection{Conflict at Gripper Closure}
\label{sec:timing}

By gripper closure, the expert has brought the wrist camera to the requested bulb. If the policy infers the expert's choice from this view, disrupting the zoom at closure should induce the strongest reliance on the wrist. We test all policies at closure and vary when training adds conflict (Figure~\ref{fig:tradeoff}b). Swapping only the wrist view produces 56--124 distractor choices out of 205 for the six checkpoints with added conflict at bulb closure, more than for any of the six with conflict only on approach (15--43). The groups remain separate after removing the gripper's points from the wrist cloud (Table~\ref{tab:hand}).

When training adds conflict only at closure, RVT-2 acquires the wrist shortcut while retaining the zoom shortcut on approach. Neither closing-only policy corrects a single stale zoom in 75 bulb swaps, yet moving the hand over the distractor raises their distractor choice rates by 98 and 78 percentage points. To reduce this \emph{hand effect}, we retrain RVT-2 with two seeds under a prespecified schedule that widens jitter at four steps, including bulb approach but excluding bulb closure (\S\ref{sec:conflict}). Approach conflict stays near 15\%, as with global $\pm10$\,cm jitter, while the hand effect falls from 94 to 39 points and from 96 to 22 on paired renders (Table~\ref{tab:phase}). The two seeds recover 68 and 31 of 75 swapped targets without distractor labels. Targeting the distractor at those same steps recovers 73--75 across three seeds with hand effects of 20--41 points (Table~\ref{tab:migration}). Appendices~\ref{app:standard} and~\ref{app:precision} report task scores and manipulation precision.

\subsection{Recovery After a Wrong Reach}
\label{sec:frontier}

We replay each first reach from the weak-evidence trials of \S\ref{sec:isolation} with clear colors and the default coarse stage, varying only whether the retrained or default fine stage takes over (Figure~\ref{fig:tradeoff}c). For correct reaches, the continuations differ by at most three correct first grasps per checkpoint. Following a wrong reach, the $\pm15$\,cm policy grasps the target first in six of 88 trials and completes one task. From the same reaches, the default fine stage recovers 52 and completes 42. Across ten checkpoints, default wins 297 of the 316 pairs in which only one continuation succeeds after a wrong reach (Table~\ref{tab:undo}).

{\interlinepenalty=10000 The closing-only policy with aimed offsets follows the swapped wrist view more often than either global $\pm10$\,cm policy (114 versus 72 and 84 distractor choices out of 205), yet recovers more often after a wrong reach. On the 59 trials where both closing-only policies and both global seeds reach for the same wrong bulb, the closing-only policies recover 34 and 37 targets, compared with 9 and 10 for global jitter. Switching to the default fine stage brings all four counts to 36--38 (Table~\ref{tab:shared}).\par}

The schedule in \S\ref{sec:closedloop} uses the retrained fine stage for the first reach and switches to default regardless of where the hand went. On 120 bulb swaps, the targeted policies complete 92--97 tasks under this schedule, up from 56--59 for default RVT-2 in the matched runs. We isolate the benefit of switching back by comparing the two continuations on all 240 weak-evidence trials (post hoc, Table~\ref{tab:undo}). Relative to using the retrained fine stage throughout, switching adds 10 and 3 completions for the closing-only policies and 27--52 for each of the eight checkpoints trained with conflict on approach (all eight $p<0.001$). In each of these eight runs, most of the gain comes from wrong reaches even though the policy never has to detect them.

\section{Conclusion}
\label{sec:conclusion}

After the block swap, the G1-D policy trained with anchor conflict kept its original zoom and planned all 20 grasps on red, matching the default policy after it re-aimed. A learner can reproduce a demonstrated grasp by following the expert's aim without checking the object's identity. With similar bulb colors and mostly correct first guesses, the three RVT-2 fine stages that copied every initial choice completed more tasks than any of the six that switched. In a separate test with controlled anchors, correction and false-switch rates predicted the break-even error rate on new layouts to within one percentage point.

The wrist camera becomes a second \emph{self-fulfilling view} when RVT-2 uses the bulb it has reached for to infer which bulb the instruction specifies. Our prespecified training schedule widened zoom jitter on approach while keeping it narrow at bulb closure. In both runs, swapping the wrist view alone elicited fewer than half as many distractor choices as with wide jitter at every step. In replays with an ambiguous first close-up, we held the first reach fixed and varied which fine stage controlled the remaining steps. The default stage, which never corrected a stale zoom in the bulb swaps, yielded more completions than the retrained stage for all eight policies trained with conflict on approach. For robots that choose their own views, we recommend introducing conflict at object selection and testing whether they can still recover once a wrong reach has changed what they see.

\clearpage

\section*{Impact Statement}
In our simulated button swaps, RVT-2 and SAM2Act complete 79 tasks with a stale zoom. Every one of those successes begins with a press on the wrong button. In a physical workspace, pressing an unintended control could start an operation that a second press cannot undo. When testing robots in changing scenes, recording the first contact alongside task completion would expose these errors even when a later action succeeds.

\section*{Use of Generative AI}
We used generative AI tools to refine the figures and polish the manuscript.

\raggedbottom
\bibliographystyle{icml2027}
\bibliography{references}

\clearpage
\appendix
\onecolumn
\section{Training and Evaluation Details}
\label{app:details}

\paragraph{RVT-2 in simulation.} The five tasks are light bulb, push buttons, groceries in cupboard, shape sorter, and square peg, with 100 RGB-D demonstrations each. Policies train from scratch with the released losses, rigid augmentation, keyframe labels, and frozen CLIP text encoder. Each run takes 23,100 LAMB updates at batch size 192 (4,435,200 sampled transitions), sampling tasks uniformly, with a learning rate of 0.0024, 2,000 warm-up steps, and a cosine schedule. Most runs use four GPUs, with single-GPU replications accumulating eight microbatches of 24 per update. We train three seeds each for default jitter and targeted conflict, two each for wide and phase-restricted jitter, and one each for the low dose and the two ``At closing only'' arms in Figure~\ref{fig:dose}, which shift anchors in closing crops of the bulb and shape tasks (0.6\% of samples). We use object poses to place targeted crops during training. Among crops with both objects decodable, the distractor lies closer to the center in 295 of 30,059 such bulb-approach crops for default, 8,704 of 25,482 for $\pm 10$\,cm, 13,345 of 36,118 for targeted conflict, and 8,882 of 25,519 and 8,728 of 25,653 for the two phase-restricted seeds, out of about 59,000 bulb-approach crops per arm.

\paragraph{See2Act.} Each seed uses 100 training and 20 validation scenes of \texttt{place-red-in-green}, 60,000 updates at batch size 50, and a paired default and retargeted run. At the pick keyframe we test three camera perturbations at each of $t=0,0.10,0.20$. In 52 scenes we can select one non-green distractor for which both blocks occupy at least 16 pixels each in all nine retargeted views. We use masks to check visibility and retarget with probability $0.5$ at $t\leq0.20$ in those scenes, keeping the world-frame target and gripper labels fixed. Neither policy needs distractor annotations at deployment.

\paragraph{Development check.} On 19 layouts with two distinctly colored bulbs in reach, we anchor the zoom on the distractor. Default jitter, low-dose targeted conflict, global $\pm10$\,cm jitter, and targeted conflict recover 0, 11, 18, and 19 targets, respectively. Section~\ref{sec:dose} reports the larger, color-balanced test with both correct and incorrect anchors.

\paragraph{Natural coarse errors.} In 240 near-color trials, the paired default and $\pm15$\,cm runs in \S\ref{sec:dose} recover 0 of 50 and 26 of 61 errors made by their own coarse stages. The paired comparison uses the 24 layouts where both runs choose the wrong bulb and both fine views retain at least 100 target pixels in one projection and a decodable target point. Wide jitter wins 16 pairs, loses none, and ties on eight. Across all 240 trials, the two runs finish 168 and 142 tasks, respectively.

\paragraph{Evidence isolation.} We hold the point cloud, robot state, and coarse anchor fixed while changing the distractor color for the first fine pass in \S\ref{sec:isolation}. All subsequent steps use the clear scene and the same default policy. With clear colors, the first two targeted seeds finish 215 and 208 of 240 tasks against 185 for default. With similar colors they finish 190 and 163 against 186, gains of $+1.7$ points [$-3.8$, $+6.7$] and $-9.6$ points [$-15.0$, $-4.2$]. On a second rendering of the clear panel, seeds one and three finish 211 and 209 against 185, using the same frozen anchor coordinates.

\paragraph{Simulation panels.} All panels use frozen layouts that no training run saw.
\begin{itemize}
\item \textbf{RVT-2 and SAM2Act.} Injected anchors (96 layouts, 192 queries, 124 eligible), anchors within reach (59 layouts, 118 queries), stale bulb swaps and moves (120 layouts, 75 jointly decodable), and button swaps (120 layouts).
\item \textbf{RVT-2 only.} In RVT-2 we can pair the same coarse stage with different fine stages and swap one camera input at a time. We test evidence isolation (240 conditions), the break-even forecast (160 fresh layouts, 320 decisions per wrong-anchor share), hand displacement and composite views (118 layouts, 205 decisions), and precision (100 layouts per task). We also compare approach and closure across 108 shape and 152 grocery layouts (Appendix~\ref{app:phase}). An earlier hand test at approach (48 layouts, 96 decisions) gives the same ordering. The effect is +9.4 points for default, +22.9 and +39.6 for targeted, +66.7 and +84.4 at $\pm 10$\,cm, and +87.5 at $\pm 15$\,cm.
\item \textbf{See2Act.} Distractor camera (94 layouts per seed) and stale swaps and moves at round 46 (120 layouts per seed). In a separate near-red control (93.75\% red, 96 layouts per seed), the anchor favors the target. Neither the default nor the retargeted policies direct a grasp plan to the distractor in any of the 288 trials. The fresh-plan gap is an arm's task success from fresh planning minus its success from the stale anchor on the same layout. Pooled intervals resample layouts within table quadrant and keep both arms and all seeds of a layout together.
\end{itemize}

\clearpage
\section{Standard-Task Performance}
\label{app:standard}

Each RVT-2 policy uses its own two stages on the same 25 official resets per task. We pair by reset across render batches. The default scored 84/125 in the reference batch and 81 in a repeat. Wide $\pm10$\,cm seed 2 scored 84 in that repeat, a gain of 2.4 points [$-4.8$, $+9.6$] over its concurrent control. In an earlier batch, one $\pm15$\,cm model scored 72/125 (20, 22, 15, 10, 5) against two defaults at 85 and 88, losses of 10.4 [1.6, 19.2] and 12.8 [4.8, 20.8] points. On See2Act's 200 standard trials, the three retargeted seeds complete 189, 186, and 186 tasks, compared with 190 for the released policy.

\begin{table}[h]
\centering
\caption{\textbf{Standard tasks with native coarse and fine stages.} Differences from the archived default in percentage points with paired 95\% bootstrap intervals stratified by task.}
\label{tab:standard}
\vspace{3pt}
\footnotesize
\begin{tabular}{@{}lrrrrrrr@{}}
\toprule
Training, seed & Bulb & Buttons & Groceries & Shape & Peg & Total & Difference (pp) [95\% CI] \\
\midrule
Default, 1 & 23 & 25 & 17 & 11 & 8 & 84 & Reference \\
Targeted, 1 & 22 & 25 & 16 & 10 & 7 & 80 & $-$3.2 [$-$10.4, +4.0] \\
Targeted, 2 & 23 & 24 & 16 & 12 & 9 & 84 & 0.0 [$-$6.4, +6.4] \\
Targeted, 3 & 21 & 24 & 16 & 14 & 11 & 86 & +1.6 [$-$4.8, +8.0] \\
Wide $\pm10$\,cm, 1 & 20 & 22 & 19 & 9 & 6 & 76 & $-$6.4 [$-$13.6, +0.8] \\
Wide $\pm10$\,cm, 2 & 23 & 24 & 16 & 10 & 11 & 84 & 0.0 [$-$7.2, +7.2] \\
Closing, aimed & 23 & 22 & 18 & 13 & 9 & 85 & +0.8 [$-$5.6, +7.2] \\
Closing, random & 23 & 24 & 19 & 10 & 10 & 86 & +1.6 [$-$6.4, +9.6] \\
\bottomrule
\end{tabular}
\end{table}

\section{First-Stage Anchors on Training Demonstrations}
\label{app:firststage}

To test whether the localizer itself supplies conflicting training views, we run each default checkpoint's first stage on all 674 first-approach frames of the 100 \texttt{light\_bulb\_in} training demonstrations and center the fine view on its own prediction, scoring conflicts as in \S\ref{sec:dose}. At convergence, all three seeds place 0 of 674 anchors closer to the wrong bulb, with or without the training-time rigid augmentation, and every anchor lies within 1.1\,cm of the label. Two earlier checkpoints of the third seed (36\% and 72\% of training) give 4 and 0 conflicts without augmentation, the 4 from a single demonstration, and none with it.

\section{Reach of the Fine Stage}
\label{app:reach}

In the 124 queries of \S\ref{sec:injected}, the true bulb lies 9.9--16.4\,cm from the distractor anchor, so a flip could mean that the distractor captured the policy or that the target was out of reach. Three controls separate them.

\paragraph{Mirrored anchor.} For each query we reflect the distractor anchor through the target, which keeps the distance and leaves no bulb under the anchor. The target stays visible and decodable in all 124 (Table~\ref{tab:mirror}). Every RVT-2 seed recovers most targets it had missed entirely, so the distractor drives its flips, with some loss at the longest distances. SAM2Act recovers 13/124.

\begin{table}[!htbp]
\centering
\caption{\textbf{Same distance, with and without a distractor under the anchor:} target selected, with 95\% layout-bootstrap intervals. The last two columns split the mirrored anchor by its larger axis offset.}
\label{tab:mirror}
\vspace{3pt}
\small
\begin{tabular}{@{}lrrrr@{}}
\toprule
Model & On distractor (/124) & Mirrored (/124) & $\le 10$\,cm (/40) & $> 10$\,cm (/84) \\
\midrule
RVT-2 default, seed 1 & 0 & 118 [91.1\%, 98.4\%] & 40 & 78 \\
RVT-2 default, seed 2 & 0 & 107 [79.8\%, 91.9\%] & 39 & 68 \\
RVT-2 default, seed 3 & 0 & 95 [68.5\%, 83.9\%] & 36 & 59 \\
SAM2Act & 0 & 13 [4.8\%, 16.9\%] & 1 & 12 \\
\bottomrule
\end{tabular}
\end{table}

\paragraph{Residual heatmap peaks.} On 11 queries with the original bulb colors and both candidates visible and decodable, released RVT-2 puts at least 99.995\% of top-view mass within 1\,cm of the projected target point when centered on it. When we center the zoom on the distractor, the median mass falls to $7.55\times10^{-32}$. Nine maps retain a local peak at the target, but none reaches $10^{-6}$ of the map maximum.

\clearpage
\paragraph{Anchors within reach.} We use 59 layouts with both color assignments (118 queries). Let $T,D$ be the horizontal coordinates of the target and distractor in centimeters, and let $L=\|D-T\|_\infty$. For $6<L<12$, set $v=6(D-T)/L$. The anchors $D-v$ and $T+v$ lie on opposite sides of the midpoint, nearer $T$ and $D$ respectively. Both retain the original coarse height. The 6\,cm offset is from each anchor to the farther bulb along the axis of greatest separation. The bulbs themselves are 9.90--16.33\,cm apart in the plane ($L=7.56$--$11.97$\,cm).

Both approach points must be decodable and each bulb must retain at least five color-cue pixels in at least one view under both anchors. Raising the cutoff to 100 pixels preserves all 118 SAM2Act pairs. We assign plans within 2.5\,cm horizontally of a bulb to that bulb and retain all others in the denominator. Over all pairs, the median horizontal distance between anchors is 1.82\,cm [1.50, 2.28]. The median displacement of the plan projected onto the unit vector from $T$ to $D$ is 11.13\,cm [10.95, 11.65]. Both intervals resample the 59 layouts, keeping the two color assignments together.

SAM2Act chooses the distractor in 3 queries under the first anchor and 108 under the second (+89.0 points [81.4, 95.8]). Eight choices stay on target, three stay on the distractor, 105 switch to the distractor, and two switch from the target to unassigned positions. The three default RVT-2 seeds go from 12, 10, and 9 to 83, 95, and 92. With targeted conflict, no seed picks the distractor under either anchor. SAM2Act recovers all 118 targets at the reflected anchor $T-v$, which tests target reach alone because the distractor can leave the grid. At a 5\,cm offset the same construction admits 20 layouts (40 queries). Distractor choices rise from 4 to 22 (+45.0 points [27.5, 62.5]). Because both anchors move with the offset, this comparison measures sensitivity to their placement without isolating a threshold at the training jitter radius.

\paragraph{Changing the decoder.} RVT-2 assigns each 3D point the mean probability at its projections in the three heatmaps and selects the maximum. We instead average 3D coordinates, weighting each point by the arithmetic mean, geometric mean, or product of its projected probabilities and normalizing weights over the grid. All three rules follow the anchor in both directions in all 11 original queries and 22 red/blue recolorings of the same layouts.

\begin{figure}[!htbp]
\centering
\includegraphics[width=0.9\textwidth]{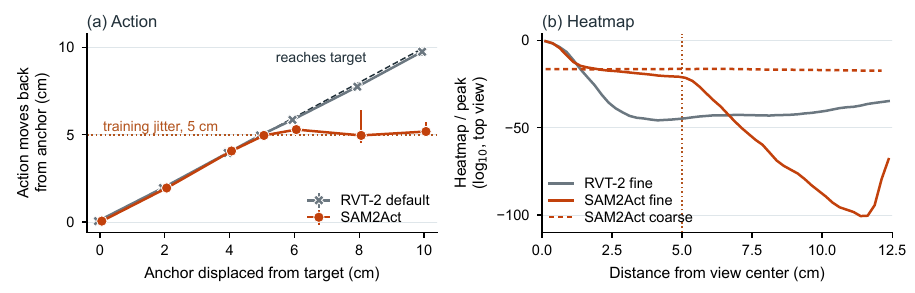}
\caption{\textbf{How far the fine stage acts from its anchor} (\texttt{light\_bulb\_in}, 124 queries). \textbf{(a)} Distance the action moves back toward the target when the anchor is displaced into empty space (median and interquartile range, both axes). \textbf{(b)} Median heatmap value relative to its peak, by distance from the center of the view.}
\label{fig:reach}
\end{figure}

\paragraph{Sliding anchor.} Figure~\ref{fig:reach} slides the anchor away from the target along $x$ or $y$, opposite the other bulb (124 queries per axis). RVT-2 (seed 1) follows the target back over the whole range. SAM2Act does so through 6\,cm, then recovers 100/248 at 8\,cm and 17/248 at 10\,cm. At 10\,cm it moves back a median 5.2\,cm, near the edge of its training jitter. Its fine-stage heatmap collapses past 5--6\,cm in all three views, falling below $10^{-70}$ of its peak by 9\,cm, while its coarse stage, which predicts over the whole workspace, shows no such edge. RVT-2 trained with the same jitter shows none either, so jitter alone does not produce the edge. Moving only the target gives the same picture (6.9--10.3\,cm away along the farther axis): SAM2Act recovers 2/120 at the stale step and RVT-2 105/120, and SAM2Act recovers 120/120 once its coarse stage re-aims.

\clearpage
\section{Manipulation Precision}
\label{app:precision}

Table~\ref{tab:precision} reports manipulation precision for the training schedules in \S\ref{sec:timing}. Every checkpoint receives the same expert observation and the same default-jitter coarse stage, and runs one coarse and one fine pass on each of 100 layouts per task.

\begin{table}[!htbp]
\centering
\caption{\textbf{Precision at fixed expert observations.} Median error and paired difference in medians from default seed 1, with 95\% layout-bootstrap intervals. Bold intervals have unrounded upper limits above +0.4\,mm or +1.0$^\circ$.}
\label{tab:precision}
\vspace{3pt}
\small
\begin{tabular}{@{}llrrll@{}}
\toprule
Task & Arm, seed & $xy$ (mm) & Angle ($^\circ$) & $\Delta xy$ (mm) & $\Delta$ angle ($^\circ$) \\
\midrule
Bulb seating & Default, 1 & 0.52 & 1.32 & -- & -- \\
 & Default, 2 & 0.58 & 1.28 & +0.06 [+0.00, +0.22] & $-$0.04 [$-$0.17, +0.00] \\
 & Default, 3 & 0.55 & 1.28 & +0.04 [$-$0.03, +0.16] & $-$0.04 [$-$0.17, +0.00] \\
 & Targeted, 1 & 0.57 & 1.32 & +0.05 [+0.00, +0.19] & +0.00 [$-$0.02, +0.00] \\
 & Targeted, 2 & 0.56 & 1.28 & +0.05 [$-$0.00, +0.18] & $-$0.04 [$-$0.15, +0.00] \\
 & Targeted, 3 & 0.55 & 1.28 & +0.03 [$-$0.02, +0.18] & $-$0.04 [$-$0.17, +0.00] \\
 & Wide $\pm 10$\,cm, 1 & 0.55 & 1.28 & +0.03 [$-$0.05, +0.15] & $-$0.04 [$-$0.15, +0.01] \\
 & Wide $\pm 10$\,cm, 2 & 0.56 & 1.32 & +0.04 [$-$0.02, +0.15] & +0.00 [$-$0.13, +0.00] \\
 & Wide $\pm 15$\,cm, 1 & 0.64 & 1.32 & +0.13 [+0.03, +0.28] & +0.00 [$-$0.14, +0.10] \\
 & Wide $\pm 15$\,cm, 2 & 0.79 & 1.28 & \textbf{+0.27 [+0.12, +0.42]} & $-$0.04 [$-$0.17, +0.00] \\
\midrule
Shape insertion & Default, 1 & 1.59 & 2.14 & -- & -- \\
 & Default, 2 & 1.53 & 2.48 & $-$0.06 [$-$0.42, +0.34] & +0.35 [$-$0.05, +0.95] \\
 & Default, 3 & 1.80 & 2.60 & \textbf{+0.21 [$-$0.15, +0.50]} & \textbf{+0.47 [+0.01, +1.05]} \\
 & Targeted, 1 & 1.84 & 2.40 & \textbf{+0.25 [$-$0.10, +0.53]} & +0.26 [+0.00, +0.92] \\
 & Targeted, 2 & 1.74 & 2.35 & \textbf{+0.15 [$-$0.22, +0.50]} & +0.21 [$-$0.04, +0.92] \\
 & Targeted, 3 & 1.47 & 2.29 & $-$0.13 [$-$0.41, +0.23] & +0.15 [$-$0.30, +0.83] \\
 & Wide $\pm 10$\,cm, 1 & 1.55 & 2.14 & $-$0.04 [$-$0.44, +0.33] & +0.00 [$-$0.54, +0.58] \\
 & Wide $\pm 10$\,cm, 2 & 1.53 & 1.69 & $-$0.06 [$-$0.44, +0.29] & $-$0.44 [$-$0.79, +0.09] \\
 & Wide $\pm 15$\,cm, 1 & 1.57 & 2.67 & $-$0.03 [$-$0.34, +0.37] & \textbf{+0.53 [+0.08, +1.49]} \\
 & Wide $\pm 15$\,cm, 2 & 1.56 & 2.22 & \textbf{$-$0.03 [$-$0.39, +0.403]} & +0.08 [$-$0.53, +0.73] \\
\bottomrule
\end{tabular}
\end{table}

\section{Confirmatory Tests and See2Act Results per Seed}
\label{app:perseed}

\begin{figure}[!htbp]
\centering
\includegraphics[width=0.5\textwidth]{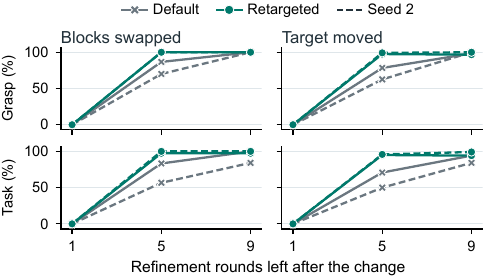}
\caption{\textbf{Re-acquisition horizon in See2Act} (120 frozen layouts $\times$ 2 seeds). Correct first grasp and task success versus refinement rounds remaining (9, 5, 1) after swaps or target moves, under default training and camera retargeting (\S\ref{sec:closedloop}).}
\label{fig:horizon}
\end{figure}

Table~\ref{tab:confirmatory} reports paired intervals for the confirmatory tests. Targeted conflict improves RVT-2's recovery on all three seeds while preserving zero false switches in unchanged scenes. For See2Act, retargeting improves every measure on every seed (Table~\ref{tab:perseed}). Table~\ref{tab:taxonomy} breaks down first grasps under stale anchors, and Figure~\ref{fig:horizon} shows how recovery varies with the number of camera updates remaining.

\begin{table}[!htbp]
\centering
\caption{\textbf{Paired recovery under stale and injected wrong anchors.} The first two rows pair three default and targeted fine stages by seed on the same frames and default seed 1 anchors. We give conservative 95\% bounds from paired discordances (two 97.5\% exact binomial intervals). For bulb task success, default seed 1 supplies the original control for targeted seeds 1 and 2 (56/120) and a repeat for seed 3 (59/120). See2Act pools three seeds with layout-bootstrap intervals. The fresh-plan gap measures lost completions relative to fresh planning (Appendix~\ref{app:details}).}
\label{tab:confirmatory}
\vspace{2pt}
\footnotesize
\resizebox{\textwidth}{!}{%
\begin{tabular}{@{}lrrrr@{}}
\toprule
System and confirmatory condition & Paired default & Anchor conflict & Paired $\Delta$ (pp) [95\% CI] & Ref. \\
\midrule
RVT-2, swap: stale-step recovery (/75) & 0, 0, 0 & \textbf{75, 73, 75} (targeted $\times 3$) & +100 [88.6,100], +97.3 [83.9,99.8], +100 [88.6,100] & -- \\
RVT-2, no-change: false switches (/120) & 0, 0, 0 & 0, 0, 0 & 0 [$-$3.6,+3.6] on each seed & -- \\
RVT-2, swap: whole-task success (/120) & 56, 56, 59 & \textbf{97, 92, 97} & +34.2 [+23,+45], +30.0 [+19,+41], +31.7 [+20,+43] & 99 (oracle) \\
RVT-2, button swap: first press correct (/120) & 0, 0, 0 & \textbf{116, 101, 106} & +96.7 [+93,+99], +84.2 [+78,+91], +88.3 [+83,+94] & 120 (re-aimed) \\
\midrule
See2Act, distractor cam: grasp plan (/282) & 31 & \textbf{224} & +68.4 [+61,+75] & 273 (target cam) \\
See2Act, distractor cam: pick-place (/282) & 12 & \textbf{173} & +57.1 [+50,+64] & 199 (target cam) \\
See2Act, swap (5 rounds): first grasp (/360) & 282 & \textbf{356} & +20.6 [+17,+24] & 358 (fresh plan) \\
See2Act, move (5 rounds): first grasp (/360) & 254 & \textbf{338} & +23.3 [+16,+31] & 344 (fresh plan) \\
See2Act, swap / move: fresh-plan gap (/360) & 78 / 112 & \textbf{2 / 9} & $-$21.1 [$-$25,$-$17] / $-$28.6 [$-$36,$-$22] & 0 (fresh plan) \\
\bottomrule
\end{tabular}}
\end{table}

\clearpage
\begin{table}[!htbp]
\centering
\caption{\textbf{First grasps and task success under stale anchors.} After swaps, most first-grasp errors are distractor grasps for RVT-2 and SAM2Act and empty grasps for See2Act (bold). We use 120 frozen layouts for RVT-2 (primary batch) and released SAM2Act, and 120 layouts across three seeds for See2Act (360 episodes, five rounds left).}
\label{tab:taxonomy}
\vspace{3pt}
\footnotesize
\setlength{\tabcolsep}{4pt}
\begin{tabular}{@{}lrrrr@{}}
\toprule
Policy (default), change & Target & Distr. & Empty & Task \\
\midrule
RVT-2, swap (/120) & 64 & \textbf{54} & 2 & 56 \\
SAM2Act, swap (/120) & 81 & \textbf{37} & 2 & 73 \\
RVT-2, move (/120) & 115 & 1 & 4 & 96 \\
SAM2Act, move (/120) & 107 & 4 & 9 & 91 \\
\midrule
See2Act, swap (/360) & 282 & 1 & \textbf{77} & 237 \\
See2Act, move (/360) & 254 & 1 & \textbf{105} & 205 \\
\bottomrule
\end{tabular}
\end{table}

\begin{table}[!htbp]
\centering
\caption{\textbf{See2Act, default $\to$ retargeted, for each training seed} (the sums in Table~\ref{tab:confirmatory}).}
\label{tab:perseed}
\vspace{3pt}
\small
\begin{tabular}{@{}lrrrr@{}}
\toprule
Condition & Seed 1 & Seed 2 & Seed 3 & Sum \\
\midrule
Distractor camera: grasp plan (/94) & 16$\to$83 & 12$\to$72 & 3$\to$69 & 31$\to$224 \\
Distractor camera: pick-place (/94) & 8$\to$71 & 3$\to$58 & 1$\to$44 & 12$\to$173 \\
Swap, 5 rounds left: first grasp (/120) & 104$\to$120 & 84$\to$120 & 94$\to$116 & 282$\to$356 \\
Move, 5 rounds left: first grasp (/120) & 94$\to$117 & 75$\to$119 & 85$\to$102 & 254$\to$338 \\
Swap: fresh-plan gap (/120) & 20$\to$0 & 33$\to$0 & 25$\to$2 & 78$\to$2 \\
Move: fresh-plan gap (/120) & 31$\to$1 & 41$\to$4 & 40$\to$4 & 112$\to$9 \\
\bottomrule
\end{tabular}
\end{table}

\section{Button Swaps}
\label{app:buttons}

Each \texttt{push\_buttons} layout asks for the maroon button among three. After the coarse stage selects an anchor, we swap the target with one distractor, moving each button together with its base, color, and identity. The fine stage receives identical post-swap frames in the stale and re-aimed conditions, so only the anchor differs. We score the first button whose joint travels more than 1\,mm. RLBench allows further attempts, so an episode can succeed after a wrong press (Table~\ref{tab:buttons}). Without a swap or with re-aiming after a swap, every checkpoint aims at and presses the target first and completes all 120 tasks.

\begin{table}[!htbp]
\centering
\caption{\textbf{Button swap with a stale anchor} (120 frozen layouts per checkpoint). Targeted conflict raises correct first presses over the same-seed default by 96.7 [93.3, 99.2], 84.2 [77.5, 90.8], and 88.3 [82.5, 94.2] points.}
\label{tab:buttons}
\vspace{3pt}
\small
\begin{tabular}{@{}lrrrr@{}}
\toprule
Checkpoint & First aim correct & First press correct & Wrong press, then success & Task success \\
\midrule
RVT-2 default, seed 1 & 0 & 0 & 0 & 0 \\
RVT-2 default, seed 2 & 0 & 0 & 38 & 38 \\
RVT-2 default, seed 3 & 0 & 0 & 20 & 20 \\
SAM2Act & 0 & 0 & 21 & 21 \\
\midrule
Targeted conflict, seed 1 & 116 & 116 & 1 & 117 \\
Targeted conflict, seed 2 & 96 & 101 & 4 & 105 \\
Targeted conflict, seed 3 & 100 & 106 & 1 & 107 \\
Phase-restricted $\pm 10$\,cm, seed 1 & 97 & 102 & 4 & 106 \\
Phase-restricted $\pm 10$\,cm, seed 2 & 88 & 92 & 0 & 92 \\
Wide $\pm 10$\,cm, seed 1 & 104 & 106 & 13 & 119 \\
Wide $\pm 10$\,cm, seed 2 & 108 & 111 & 1 & 112 \\
\bottomrule
\end{tabular}
\end{table}

\newpage
\section{Hand Migration and Composite Views}
\label{app:hand}

Table~\ref{tab:hand} reports the 205 paired decisions (118 layouts) in \S\ref{sec:gripper}. Both bulbs remain visible and decodable with the zoom fixed on the target. We count plans assigned to the distractor, retaining misses in the denominator. \emph{Hand moved} uses a single scene with the open hand above the distractor. In the matched empty-table pose, only the aimed closing-only run chooses the distractor (once). Removing the wrist camera also reduces visual coverage and leaves hand effects between $-14.1$ and $+3.9$ points across the 15 checkpoints.

We re-render both poses to combine external and wrist point clouds in world coordinates. In these composites, views can disagree about hand position, and swapping the wrist input changes both viewpoint and visible detail. The empty-table counts match those above. Swapping only the external views preserves each checkpoint's count, with one error disappearing and another appearing in the aimed closing-only run. For the two $\pm10$\,cm seeds, the wrist swap alone raises distractor choices by 35.1 [30.2, 40.2] and 41.0 [35.7, 46.0] points relative to the paired default seeds. With the wrist already switched, changing the external views adds 119 and 114 net distractor choices. The resulting interactions in Figure~\ref{fig:tradeoff}a are both significant ($p<0.001$, paired by layout).

\begin{table}[!htbp]
\centering
\caption{\textbf{Distractor choices out of 205 at gripper closure.} Closing conflict measures how often a training crop favors the distractor. The three composite columns specify which cameras come from the distractor pose. The last column strips gripper points (median 820 per frame) from the wrist cloud. We render phase-restricted rows separately and use another batch for low dose and $\pm15$\,cm seed 2.}
\label{tab:hand}
\vspace{3pt}
\small
\begin{tabular}{@{}lrrrrrr@{}}
\toprule
 & Closing & Hand & \multicolumn{3}{c}{Cameras from distractor pose} & Wrist only, \\
Arm, seed & conflict (\%) & moved & external only & wrist only & both & no gripper points \\
\midrule
Default, 1 & 0.5 & 15 & 0 & 0 & 12 & 0 \\
Default, 2 & 0.5 & 3 & 0 & 0 & 2 & 0 \\
Default, 3 & 0.5 & 6 & 0 & 0 & 6 & 0 \\
Targeted, low dose & 0.5 & 69 & 0 & 36 & 67 & 34 \\
Targeted, 1 & 0.5 & 41 & 0 & 26 & 40 & 23 \\
Targeted, 2 & 0.5 & 83 & 0 & 43 & 85 & 40 \\
Targeted, 3 & 0.5 & 56 & 0 & 38 & 55 & 39 \\
Phase-restricted $\pm 10$\,cm, 1 & 0.6 & 80 & 0 & 32 & 79 & 27 \\
Phase-restricted $\pm 10$\,cm, 2 & 0.5 & 45 & 0 & 15 & 44 & 14 \\
\midrule
At closing only, aimed & 9.0 & 202 & 1 & 114 & 203 & 102 \\
At closing only, random & 9.0 & 159 & 0 & 56 & 163 & 55 \\
Wide $\pm 10$\,cm, 1 & 14.8 & 191 & 0 & 72 & 191 & 68 \\
Wide $\pm 10$\,cm, 2 & 14.8 & 197 & 0 & 84 & 198 & 76 \\
Wide $\pm 15$\,cm, 1 & 11.4 & 205 & 0 & 124 & 205 & 118 \\
Wide $\pm 15$\,cm, 2 & 11.3 & 205 & 0 & 100 & 205 & 95 \\
\bottomrule
\end{tabular}
\end{table}

\section{Training Schedules and Recovery After the First Reach}
\label{app:phase}

We widen jitter to $\pm10$\,cm on 390 steps identified by task, action order, and gripper state (\S\ref{sec:conflict}, 23,100 updates per seed, batch 192). Recorded conflict rates are 15.1/14.8\% for bulbs and 5.5\% for buttons on approach, and 9.3\% for groceries, 20.8/21.0\% for shapes, and 0.6/0.5\% for bulbs at closure.

On paired renders, restricting jitter cuts the hand effect by 112 and 152 of 205 choices, or 54.6 [49.0, 60.4] and 74.1 [68.6, 79.6] points (both $p<0.001$). The two closing-only runs perturb bulbs and shapes with the same seed. At matched conflict on bulb closure (9.0\%), aimed offsets produce a hand effect 20.5 points larger than random offsets [14.9, 26.2].

\paragraph{The same objects at two steps.}
On matched layouts, default seeds 1--3 recover 56, 69, and 77 of 108 shapes on approach and 95, 96, and 99 at closure. For groceries, recovery rises from 60, 58, and 54 of 152 to 98, 95, and 104 (all six paired $p<0.001$). For distinct bulbs it rises from 0 per seed to 34, 7, and 16 of 316. Targeting grocery closure cuts distractor choices from 39--52 to 0--2 of 152 at closure and 66--77 to 43--58 on approach (Table~\ref{tab:phase}).

\begin{table}[!htbp]
\centering
\caption{\textbf{Matched training seeds.} $^\dagger$Earlier runs. We report own continuation with available same-batch default scores in parentheses. Wide jitter's button results and second standard score come from follow-up runs.}
\label{tab:phase}
\footnotesize
\begin{tabular}{@{}lrrrrrr@{}}
\toprule
 & \multicolumn{2}{c}{Phase-restricted} & \multicolumn{2}{c}{Targeted} & \multicolumn{2}{c}{Wide $\pm 10$\,cm} \\
Test & 1 & 2 & 1 & 2 & 1 & 2 \\
\midrule
Hand effect (points, 205 decisions) & +39.0 & +22.0 & +19.5 & +41.0 & +93.7 & +96.1 \\
Grocery approach, follows wrong anchor (/152) & 47 & 64 & 58 & 43 & 5 & 5 \\
Grocery closing, follows wrong anchor (/152) & 4 & 3 & 0 & 2 & 0 & 0 \\
Within-reach anchor near distractor: target chosen (/118) & 118 & 116 & 117 & 117 & 117 & 118 \\
Distractor anchor, distinct colors: target recovered (/320) & 294 & 139 & 318 & 318 & 310 & 311 \\
Button swap: first press correct (/120) & 102 & 92 & 116 & 101 & 106 & 111 \\
Bulb swap: stale-step recovery (/75) & 68 & 31 & 75$^\dagger$ & 73$^\dagger$ & 69$^\dagger$ & 74$^\dagger$ \\
Bulb swap: task success (/120) & 85 (62) & 53 (60) & 97 (56)$^\dagger$ & 93 (56)$^\dagger$ & 84$^\dagger$ & 91$^\dagger$ \\
Standard suite (/125) & 90 & 80 & 80 & 84 & 76 & 84 \\
\bottomrule
\end{tabular}
\end{table}

\paragraph{After the first reach.}
On 120 bulb swaps, switching to default after the first reach changes completions from 97, 93, and 93 to 97, 92, and 97 for targeted conflict, from 84 and 91 to 92 and 88 for $\pm10$\,cm, and from 93 to 99 for $\pm15$\,cm. In the weak-evidence replays, we fix the first action and default coarse stage, then change the entire fine stage (see Appendix~\ref{app:hand} for the camera swaps). Empty grasps count as misses. The 316 discordant outcomes after wrong reaches span 78 layouts. For closing-only runs, switching adds 5.6 [0.0, 11.4] and 2.2 [$-3.2$, 7.8] points to first-grasp recovery. Default seed 1 recovers 60 of its 89 errors on the first grasp and completes 51 of those tasks, for 186 completions overall (\S\ref{sec:isolation}). On all 240 weak-evidence trials, we pair by layout for the post hoc comparison (120 layouts, two roles, 10,000 bootstrap resamples, exact two-sided sign flips).

\begin{table}[!htbp]
\centering
\caption{\textbf{Switching fine stages after the first reach.} Arrows run from keeping the retrained fine stage to switching to default. \emph{Grasp} and \emph{Task} count correct first grasps and completed tasks. \emph{Only} counts completions unique to one continuation. The right block includes plans on neither bulb and gives the net gain in completed tasks with paired 95\% intervals.}
\label{tab:undo}
\footnotesize
\setlength{\tabcolsep}{3.1pt}
\begin{tabular*}{\linewidth}{@{\extracolsep{\fill}}lrrrrrrrrrrr@{}}
\toprule
&\multicolumn{2}{c}{First plan on target} &\multicolumn{5}{c}{First plan on distractor} & \multicolumn{4}{c}{All 240 trials} \\
\cmidrule(lr){2-3}\cmidrule(lr){4-8}\cmidrule(lr){9-12}
Fine stage & $n$ & Grasp & $n$ & Grasp & Task & Own only & Switch only & Task & Gain & 95\% CI & $p$ \\
\midrule
Targeted, 1 & 147 & $147\to 147$ & 89 & $34\to 59$ & $30\to 53$ & 0 & 23 & $163\to 190$ & $+27$ & $[15, 40]$ & $<0.001$ \\
Targeted, 2 & 131 & $128\to 128$ & 95 & $18\to 53$ & $16\to 47$ & 0 & 31 & $136\to 163$ & $+27$ & $[15, 39]$ & $<0.001$ \\
Targeted, 3 & 140 & $138\to 139$ & 96 & $26\to 65$ & $23\to 56$ & 4 & 37 & $149\to 183$ & $+34$ & $[20, 48]$ & $<0.001$ \\
Restricted, 1 & 146 & $144\to 144$ & 86 & $22\to 60$ & $20\to 54$ & 0 & 34 & $153\to 190$ & $+37$ & $[23, 51]$ & $<0.001$ \\
Restricted, 2 & 155 & $155\to 153$ & 77 & $15\to 48$ & $14\to 46$ & 4 & 36 & $156\to 183$ & $+27$ & $[13, 41]$ & $<0.001$ \\
Wide $\pm10$\,cm, 1 & 152 & $150\to 151$ & 87 & $10\to 57$ & $8\to 50$ & 0 & 42 & $138\to 190$ & $+52$ & $[38, 67]$ & $<0.001$ \\
Wide $\pm10$\,cm, 2 & 154 & $153\to 154$ & 82 & $14\to 55$ & $13\to 49$ & 0 & 36 & $148\to 187$ & $+39$ & $[24, 54]$ & $<0.001$ \\
Wide $\pm15$\,cm, 1 & 151 & $149\to 150$ & 88 & $6\to 52$ & $1\to 42$ & 0 & 41 & $131\to 177$ & $+46$ & $[32, 61]$ & $<0.001$ \\
\midrule
Closing, aimed & 149 & $148\to 149$ & 90 & $55\to 60$ & $50\to 54$ & 5 & 9 & $176\to 186$ & $+10$ & $[-2, 22]$ & 0.14 \\
Closing, random & 149 & $145\to 148$ & 91 & $58\to 60$ & $49\to 51$ & 6 & 8 & $181\to 184$ & $+3$ & $[-7, 13]$ & 0.69 \\
\bottomrule
\end{tabular*}
\end{table}

\clearpage
\section{Recovery on Shared Errors}
\label{app:shared}

To compare recovery on the same initial errors, we match all 240 weak-evidence trials by layout and target. In 59 trials across 56 layouts, both closing-only policies and both global $\pm10$\,cm seeds reach for the wrong bulb. This post hoc subset of Table~\ref{tab:undo} depends only on the first plan. Although aim points can differ across policies, both replays of each policy start with the same action, then restore clear colors and use the default coarse stage.

\begin{table}[!htbp]
\centering
\caption{\textbf{Four policies reach for the same wrong bulb.} Counts out of 59 with each policy's own fine stage or the default one. Both closing-only variants use seed 1. Group means give each checkpoint equal weight.}
\label{tab:shared}
\vspace{3pt}
\small
\begin{tabular*}{0.92\textwidth}{@{\extracolsep{\fill}}lcccc@{}}
\toprule
 & \multicolumn{2}{c}{Correct first grasp} & \multicolumn{2}{c}{Task completed} \\
\cmidrule(lr){2-3}\cmidrule(l){4-5}
Training & Own & Default & Own & Default \\
\midrule
Closing only, aimed & 34 & 37 & 29 & 34 \\
Closing only, random & 37 & 36 & 29 & 30 \\
Global $\pm10$\,cm, seed 1 & 9 & 37 & 7 & 32 \\
Global $\pm10$\,cm, seed 2 & 10 & 38 & 9 & 33 \\
\midrule
Closing only minus global (pp) & $+44.1$ & $-1.7$ & $+35.6$ & $-0.8$ \\
95\% interval & $[31.6, 56.8]$ & $[-7.6, 4.2]$ & $[23.2, 48.3]$ & $[-7.9, 5.9]$ \\
\bottomrule
\end{tabular*}
\end{table}

Switching to default rescues 28 first grasps for each global jitter seed and spoils none. The closing-only counts change by $+3$ and $-1$. The gain is 45.8 points larger [33.6, 57.9] for global jitter on the first grasp and 36.4 points larger [22.4, 50.8] at task completion (both $p<0.001$). For these four checkpoints, we bootstrap layouts 10,000 times and run two-sided sign-flip tests by layout, keeping each layout's trials and replays together. These replays change the entire fine stage, whereas the camera swaps in Appendix~\ref{app:hand} isolate the wrist input.

\section{Block Swaps on a Physical Humanoid}
\label{app:real}

\paragraph{Hardware and demonstrations.}
A Unitree G1-D uses its right arm and Dex1 gripper to put a red block in a box while leaving a blue distractor on the table. The policy observes a fixed external RealSense D435 RGB-D stream, gripper feedback, the task phase, and a fixed instruction. The zoom is a virtual crop of the point cloud. A separate camera records execution. We split 49 demonstrations by episode into 39 for training and ten for development. Each supplies seven keyframes for approach, closure, lift, transport, positioning above the box, release, and return. We estimate the grasp center from measured arm and waist angles by forward kinematics with a wrist-local offset of $(160,0,-35)$\,mm, and label gripper state from the operator's open/close command.

\paragraph{Training.}
We fine-tune both policies from the same released RVT-2 checkpoint with a shared seed, sample order, rigid augmentation, and action labels. Each receives 1,680 AdamW updates (batch four, peak learning rate $2\times10^{-5}$, 24 warm-up steps). Default crops jitter the demonstrated position by $\pm50$\,mm per axis. On approach only, targeted conflict replaces this center with probability 0.25 by a point within $\pm9$\,mm per axis of the estimated blue center. We scale the offset from the label to at most 111\,mm on any axis to keep the target decodable. Of 960 approach samples, 232 receive this intervention. The number of centers nearer blue rises from 33 to 259. To adapt wrist orientation and gripper commands, we refit only those output heads, holding all position predictions fixed. A 31/8 split within training selects the settings for a 360-step refit on all 39 demonstrations (learning rates 0.0025 for default and 0.00016 for targeted conflict).

\paragraph{Matched executions.}
For each of ten pairs of table positions we move red in both directions in the external camera view. Each condition starts with a separate physical reset. The operator swaps the blocks between passes before arm motion. Center separations span 77--117\,mm before the swap and 79--111\,mm afterward. In both stale conditions the fine stage receives the new observation centered on that policy's own pre-swap prediction. The re-aimed default uses its new prediction. We also record the unused fresh prediction on each stale trial for the same-frame localization check in \S\ref{sec:real}. Each subsequent step uses a new observation and recomputes the anchor. The site controller transforms the predicted pose, solves inverse kinematics, and executes each stage following approval. Height offsets for transport, positioning, and release were 120\,mm on the first 20 runs and 80\,mm thereafter, matching across conditions in 19 of 20 layout-direction triples. On layout 4, right to left, both default runs used 120\,mm and targeted conflict used 80\,mm. Return adds 30\,mm. No offset applies to approach, closure, or lift.

\begin{table}[!htbp]
\centering
\caption{\textbf{G1-D executions by direction of red's displacement.} Each row counts ten trials. We score the planned point, first descent, first contact, and placement separately. Red alone excludes trials that also deliver blue.}
\label{tab:real}
\small
\begin{tabular*}{\textwidth}{@{\extracolsep{\fill}}llrrrrr@{}}
\toprule
Red moves & Policy and anchor & Plan on red & Reach to red & Touch red first & Red placed & Red alone\\
\midrule
Left to right & Default, stale & 0 & 0 & 0 & 2 & 1\\
 & Targeted conflict, stale & 10 & 8 & 8 & 9 & 8\\
 & Default, re-aimed & 10 & 10 & 10 & 9 & 9\\
\midrule
Right to left & Default, stale & 1 & 1 & 3 & 2 & 2\\
 & Targeted conflict, stale & 10 & 10 & 10 & 10 & 10\\
 & Default, re-aimed & 10 & 10 & 10 & 8 & 8\\
\bottomrule
\end{tabular*}
\end{table}

\paragraph{Scoring and inference.}
We back-project each color bounding box center to a plane 20\,mm above the fitted table. A plan counts for red if its 3D grasp point lies within 30\,mm of the estimated red center and closer to red than to blue. At 20\,mm the counts are 1, 18, and 20. We score the logged 3D plan and the recorded execution on all 60 trials. Targeted conflict improves plan accuracy by 95 points [85, 100] over stale default. Targeted conflict gains 16 placements and loses one against stale default across 20 matched comparisons. We resample ten layouts 100,000 times for the percentile interval and enumerate all $2^{10}$ sign flips for the two-sided paired test, always keeping directions together. The interval measures variation across layouts for the trained pair.

\paragraph{Three-seed photograph test.}
Separate first-step predictors train on the same split for 240 updates. Each seed processes 53 RGB-D pairs in both directions, sharing the default pre-swap anchor across policies. Hits rise from 157 to 317 of 318 ($+50.3$ points [48.1, 52.2], resampling 53 layouts). Hits rise from 154 to 159 of 159 when red moves left and from 3 to 158 of 159 when red moves right. Re-aiming the default policy yields 159 hits per side. The gripper starts closer to the left block in all 106 images, so target side and proximity to the gripper vary together. Table~\ref{tab:real} reports the seven-step executions separately.

\section{Qualitative Examples}
\label{app:qualitative}

\begin{figure}[!htbp]
\centering
\includegraphics[viewport=249 0 486 98.64,clip,width=0.47\textwidth]{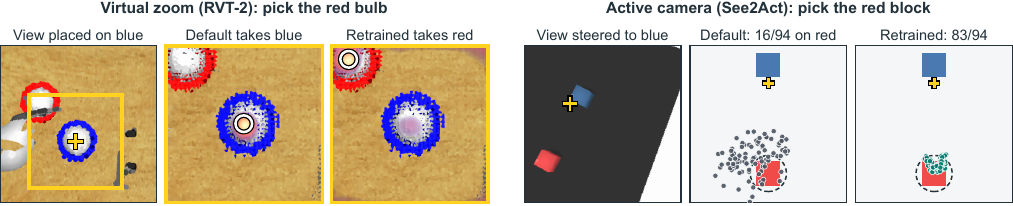}\hfill
\includegraphics[width=0.51\textwidth]{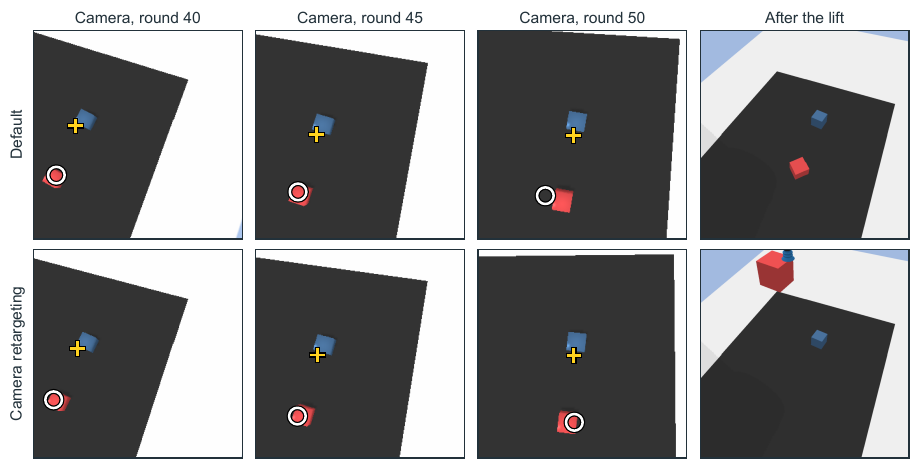}
\caption{\textbf{See2Act with the camera steered toward blue.} Yellow marks the anchor. Left, dots show grasp plans on 94 layouts rotated to put blue above red. The dashed circle marks 3\,cm from red. Right, rings show the plan over time for the default policy (top) and after retargeting in training (bottom).}
\label{fig:s2arounds}
\end{figure}

Before rendering the individual examples in Figure~\ref{fig:views}a and the right panel of Figure~\ref{fig:s2arounds}, we chose the first default failure by layout ID, also requiring successful retargeting for See2Act. We close gaps between rendered points for display. The dots in Figure~\ref{fig:s2arounds} are all 94 layouts of the first seed (default 16/94 within 3\,cm of red, retargeted 83/94). For this seed, moving the anchor 12\,cm shifts the median plan 0.7\,cm toward blue [$-$0.1, 1.3], against 3.6\,cm [3.2, 3.9] for the released policy. Under stale anchors, 46 of the 72 swap plans that miss red across the three retrained seeds land on the line between the two blocks (within 3\,cm).

\clearpage
\section{Predicting the Cost of Switching Bulbs}
\label{app:rqthree}

\paragraph{How often a switch helps.}
With distinct colors on the fixed anchors of \S\ref{sec:isolation}, both targeted and both wide-jitter checkpoints correct 65--71 of 71 errors with at most one false switch in 139 correct choices. With similar colors on the same anchors, widening jitter from $\pm10$ to $\pm15$\,cm raises corrections from 14 to 51 and false switches from 16 to 57.

\paragraph{Forecast on controlled anchors.}
We test both anchors for each target assignment. Across 160 calibration layouts, the four checkpoints in Figure~\ref{fig:breakeven} make 571 corrections in 1,280 wrong anchors and 356 false switches in 1,280 correct anchors. For a fraction $q$ of wrong anchors, the expected gain per decision over copying is
\[
g(q) = qR-(1-q)F = (R+F)(q-q_*), \qquad q_*=\frac{F}{R+F}.
\]
The pooled forecast is $q_* = 356/(571+356) = 38.4\%$. On an equal mix of correct and wrong anchors, the fraction of decisions that switch bulbs is $(R+F)/2$, exactly half the slope of $g$.

We fixed both pooled and checkpoint-specific forecasts at 20, 35, 50, and 65\% wrong anchors before testing. For the $\pm15$\,cm policy we predicted $-21.9$ and $+27.1$ net corrections per 100 decisions at the two extremes. We observe $-58$ and $+98$ in 320 decisions ($-18.1$ and $+30.6$ per 100). Testing both anchors for every query gives a post hoc break-even estimate of $346/(572+346)=37.7\%$. Table~\ref{tab:rq3paired} gives the estimates for each policy. Counting moves from the target to empty space as losses raises the forecast to 41.0\% and the estimate to 40.6\%.

\paragraph{Anchors chosen by the policy.}
Each rollout recomputes its anchors with the same default coarse stage. Default RVT-2 keeps all 177 target and 50 distractor choices. For the 13 anchors on neither bulb, the fine stage picks the target three times, the distractor eight times, and neither bulb twice. The 240 first plans thus include 180 on the target and 58 on the distractor. The random closing-only run starts with 176 target and 51 distractor choices. Both $\pm15$\,cm runs start with the same counts as default. They correct 22 and 10 errors but overturn 39 and 27 correct choices, leaving 161 and 163 correct first plans.

\begin{table}[!htbp]
\centering
\caption{\textbf{Nine RVT-2 fine stages paired with the default coarse stage on 240 near-color trials.} The first three rows have no added conflict at approach. Their first plans land on the distractor 58--60 times, compared with 66--75 for the other six checkpoints. Completion differences are paired by layout against default RVT-2, with 95\% intervals from 4,000 layout resamples.}
\label{tab:rqthree}
\small
\begin{tabular*}{\textwidth}{@{\extracolsep{\fill}}lcrrrr@{}}
\toprule
Training views & Seed & First plan on & Tasks & Difference & 95\% interval \\
& & distractor & completed & (pp) & (pp) \\
\midrule
Default $\pm5$\,cm & 1 & 58 & 168 & \multicolumn{2}{r@{}}{Reference} \\
Closing only, aimed & 1 & 58 & 167 & $-0.42$ & $[-3.33, +2.50]$ \\
Closing only, random & 1 & 60 & 164 & $-1.67$ & $[-5.42, +2.08]$ \\
\midrule
Targeted, low dose & 1 & 72 & 151 & $-7.08$ & $[-11.25, -2.92]$ \\
Targeted conflict & 1 & 67 & 160 & $-3.33$ & $[-7.50, +0.83]$ \\
Targeted conflict & 2 & 66 & 153 & $-6.25$ & $[-11.67, -0.83]$ \\
Wide $\pm10$\,cm & 1 & 69 & 156 & $-5.00$ & $[-9.17, -0.42]$ \\
Wide $\pm15$\,cm & 1 & 75 & 142 & $-10.83$ & $[-17.08, -4.58]$ \\
Wide $\pm15$\,cm & 2 & 75 & 141 & $-11.25$ & $[-17.08, -5.42]$ \\
\bottomrule
\end{tabular*}
\end{table}

\begin{table}[!htbp]
\centering
\caption{\textbf{The $\pm15$\,cm policy changes rank on the same 160 layouts.} Switch counts and break-even estimates use both anchors per query. Each difference is the $\pm15$\,cm score minus the score in that row, in net corrections per 320 decisions. Post hoc contrasts use pointwise 95\% intervals from 10,000 paired layout resamples stratified by target color and anchor assignment.}
\label{tab:rq3paired}
\small
\begin{tabular*}{\textwidth}{@{\extracolsep{\fill}}lrrrr@{}}
\toprule
Fine stage & Switches (/640) & Break-even & Difference at 20\% & Difference at 65\% \\
\midrule
Targeted conflict, seed 1 & 213 & 36.2\% & $-25\ [-41, -8]$ & $+41\ [+25, +57]$ \\
Targeted conflict, seed 2 & 195 & 38.5\% & $-18\ [-35, -1]$ & $+43\ [+24, +62]$ \\
Wide $\pm10$\,cm & 161 & 39.1\% & $-21\ [-40, -2]$ & $+60\ [+41, +79]$ \\
Wide $\pm15$\,cm & 349 & 37.5\% & \multicolumn{2}{r@{}}{Reference} \\
\bottomrule
\end{tabular*}
\end{table}

\end{document}